\documentclass[conference]{IEEEtran}
\IEEEoverridecommandlockouts

\usepackage{fontspec}
\usepackage{microtype}
\usepackage{booktabs}
\usepackage{array}
\usepackage{amsmath}
\usepackage{graphicx}
\usepackage{url}
\usepackage[hidelinks]{hyperref}

\newfontfamily\devanagarifont{NotoSansDevanagari-Regular.ttf}[Path=./]
\newfontfamily\ipafont{NotoSans-Regular.ttf}[Path=./]
\providecommand{\ipa}[1]{{\ipafont #1}}
\newcommand{\dev}[1]{{\devanagarifont #1}}

\newcolumntype{L}[1]{>{\raggedright\arraybackslash}p{#1}}
\newcolumntype{C}[1]{>{\centering\arraybackslash}p{#1}}

\begin{document}

\title{From Script to Speech: Contrast-Preserving Grapheme-to-Phoneme Frontends and Text-to-Speech for
Six Languages of Nepal}

\author{\IEEEauthorblockN{Ashish Thapa}\IEEEauthorblockA{Ampixa\\ashish@ampixa.com}}

\maketitle

\begin{abstract}
High-resource text-to-speech can learn from characters or bytes because large paired corpora expose
the spelling--sound relation many times.  For under-resourced languages that share a dominant
script, the first requirement is to preserve the contrasts that make words distinct.  We present a
family of
deterministic G2P frontends, along with accompanying TTS models, for six languages of Nepal: five
severely under-resourced languages --- Limbu, Magar, Bantawa, Gurung, and Dhimal --- along with
Nepali, the high-resource anchor.  These under-resourced languages extend Devanagari with extra
signs, nukta vowels, visarga length, glottal letters, lexical vowel contrasts, and other elements.
A generic Nepali frontend silently erases these elements, collapsing glottal stop, breathy voice,
contrastive vowel length, voiceless sonorants, gemination, and other features.  We introduce a
contrast-preservation evaluation that needs no full pronunciation dictionary, use it to audit text
frontends before synthesis, and then carry those sets to TTS diagnostics.  At the G2P level, our
frontends preserve marked contrasts where Nepali baselines score 0\%: 96.7\% for Limbu, 100\% for
Magar, and 100\% for Gurung.  Dhimal reaches 96.4\% lexicon exact match.  For hidden contrasts,
Bantawa recovers /\ipa{ɨ}/ lexically for 36.9\% of attested words.  To the best of our knowledge,
Magar, Bantawa, and Gurung have no released language-specific TTS or G2P system beyond MMS
language-identification coverage.  Limbu and Dhimal have MMS checkpoints but no explicit frontend.
We use the frontends to drive TTS and report contrast-specific diagnostics, including a Limbu
vowel-length win over MMS.  We release the frontends, tooling, and TTS model checkpoints.
\end{abstract}

\begin{IEEEkeywords}
grapheme-to-phoneme, text-to-speech, low-resource languages, Devanagari, Nepal
\end{IEEEkeywords}

\section{Introduction}
Grapheme-to-phoneme conversion is a small component, but the consequences are large.  If a writing
system does not map transparently to the phoneme inventory of the language being spoken, the
frontend can remove word-level contrasts before a recogniser or synthesiser sees them.  This is
routine in high-resource languages, where the frontend is treated as infrastructure.  Most languages
do not have that infrastructure \cite{joshi2020state,bird2020decolonising}.

This paper studies that problem for six languages of Nepal written in Devanagari: Limbu, Magar,
Bantawa, Gurung, Dhimal, and Nepali.  Nepali is not the novelty target.  It is the high-resource
anchor and the baseline that a practitioner would naturally reach for.  The other five apply the
same script to phonologies that Nepali does not have: glottal stop, vowel length, lower-mid vowels,
breathy voice, voiceless or murmured sonorants, and the high central vowel /\ipa{ɨ}/.  A Nepali
frontend therefore does not merely sound foreign on these languages; it collapses distinctions that
identify words.

We make four contributions.  First, we provide deterministic, inspectable Devanagari G2P frontends
for all six languages, grounded in published grammars and local lexical resources.  Second, we
describe a gold-free contrast-preservation test for cases where the orthography overtly marks a
contrast: Limbu, Magar, and Gurung score 96.7\%, 100\%, and 100\%, while two Nepali baselines score
0\%.  Third, we separate that from the harder recovery case where the orthography hides the
contrast: Bantawa recovers /\ipa{ɨ}/ lexically for 36.9\% of attested /\ipa{ɨ}/ words, and Dhimal
matches an independent lexicon at 96.4\% exact word accuracy.  Fourth, we use the frontends to drive
TTS and report both wins and losses: in Limbu, the explicit frontend realises vowel length where
MMS is at chance, but MMS remains cleaner overall; in Magar, an automatic breathy-voice probe is a
null result.  We do not claim TTS superiority.

The novelty claim is intentionally layered.  Magar, Bantawa, and Gurung are covered by MMS for spoken
language identification, but not for released MMS TTS or MMS ASR; to the best of our search, no
released language-specific TTS, ASR, or G2P system exists for those three languages beyond LID
coverage.  Our claim is therefore first TTS/G2P for Magar, Bantawa, and Gurung, not first speech
technology of any kind.  Dhimal already has MMS-TTS, so our claim is a first explicit standalone G2P
frontend.  Limbu has MMS-TTS and a small WikiPron list, so the claim is first large-scale
Devanagari G2P rather than first speech technology.

\begin{table*}[t]
\centering
\caption{Positioning against available alternatives.  ``Better'' here means better for the paper's
targeted task: preserving or recovering the non-Nepali contrasts in Devanagari text with an
inspectable frontend.  It is not a claim of globally better acoustic quality.}
\label{tab:alternatives}
\resizebox{0.98\textwidth}{!}{%
\small
\begin{tabular}{@{}L{1.35in}C{0.7in}C{0.75in}C{0.85in}L{2.25in}L{2.25in}@{}}
\toprule
System or resource & Explicit G2P & Target-lang. coverage & Contrast test? & What it provides & Why our frontends differ \\
\midrule
MMS character speech models \cite{pratap2024mms} & no & Limbu, Dhimal TTS/ASR; Magar, Bantawa, Gurung LID only & no & neural speech checkpoints and broad LID coverage & inspectable phone decisions; first released TTS/G2P path for Magar, Bantawa, Gurung; Limbu length contrast beats MMS despite lower overall quality \\
Nepali G2P and espeak-ng Nepali & yes, for Nepali & Nepali only & yes, as baselines & realistic fallback for Devanagari text & score 0\% on marked Limbu, Magar, Gurung contrasts; ours scores 96.7/100/100\% \\
Epitran / Indic script tools \cite{mortensen2018epitran} & yes, broad rules & major supported languages/scripts & no & useful multilingual IPA or script conversion where language modules exist & no language-specific modules for these Devanagari adaptations; does not encode the local glottal, length, breathy, or voiceless-sonorant decisions \\
WikiPron and multilingual neural G2P \cite{lee2020wikipron,zhu2022byt5} & mined or modelled & sparse or absent for targets & no & pronunciation mining and generic multilingual G2P models & no large Devanagari frontend or contrast audit for these languages; ours is grammar/lexicon-grounded and reports contrast-level statistics \\
\bottomrule
\end{tabular}
}
\end{table*}

\begin{figure*}[t]
\centering
\includegraphics[width=\textwidth]{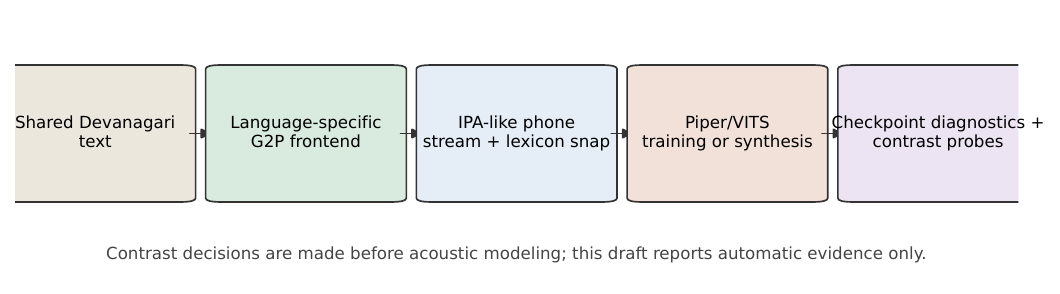}
\caption{Paper pipeline.  Language-specific G2P is the inspectable decision point; TTS and
automatic diagnostics evaluate how much of that contrast reaches speech.}
\label{fig:pipeline}
\end{figure*}

\section{Languages and Contrasts}
\label{sec:langs}
The common engineering problem is that Devanagari is being used as a shared script for languages
whose phonological inventories are not shared.  Table~\ref{tab:langs} gives the contrasts used by
the frontends and the evaluation source for each language.

\begin{table*}[t]
\centering
\caption{Languages, committed frontend contrasts, and evidence.  ``Marked'' contrasts are overtly
recoverable from Devanagari and enter the preservation test; ``hidden'' contrasts require lexical
or audio evidence and are reported separately.}
\label{tab:langs}
\resizebox{\textwidth}{!}{%
\small
\begin{tabular}{@{}L{0.55in}L{0.34in}L{1.0in}L{2.25in}L{2.45in}@{}}
\toprule
Language & ISO & Family/use in paper & Frontend contrast & Primary grounding \\
\midrule
Limbu & lif & Kiranti; worked example & \dev{ॽ}$\to$/\ipa{ʔ}, \dev{ः}$\to$/\ipa{ː}, nukta vowels /\ipa{ɛ ɔ}/ & van Driem; Michailovsky \& Everson; Noonan \\
Magar & mgp & Tibeto-Burman; first TTS/G2P & final/coda \dev{क}$\to$/\ipa{ʔ}; \dev{C्ह} breathy series & SIL Western Magar dictionary; Grunow-H{\aa}rsta \\
Gurung & gvr & Tamangic; first TTS/G2P & \dev{ल्‍ह म्‍ह न्‍ह ङ्‍ह}$\to$/\ipa{ɬ m̥ n̥ ŋ̥} & Glover \& Glover; Tamukyi app; audio pipeline \\
Bantawa & bap & Kiranti; first TTS/G2P & hidden /\ipa{ɨ}/ and /\ipa{ʔ}/ via lexicon snap & Doornenbal grammar and IPA lexicon \\
Dhimal & dhi & Dhimalic; explicit-G2P claim & hidden glottal/length; schwa and breathy series & King grammar; SIL Webonary lexicon \\
Nepali & npi & baseline anchor & no target novelty & existing production frontend \\
\bottomrule
\end{tabular}
}
\end{table*}

The contrast inventories are grounded in published grammars and orthography descriptions
\cite{vandriem1987limbu,michailovsky2002limbu,noonan2005devanagari,grunow2008magar,
glover1972gurung,doornenbal2009bantawa,king2009dhimal}, then checked against the language-specific
lexica and speech corpora available to the project.

These languages expose two distinct script--phonology mismatches.  In the first, the orthography
marks a contrast, but a generic Nepali frontend ignores or breaks it.  Limbu writes the glottal stop
as \dev{ॽ}, length as \dev{ः}, and lower-mid vowels with nukta; Magar writes final \dev{क} where the
target phone is /\ipa{ʔ}/ and uses conjuncts for breathy series; Gurung writes
sonorant+\dev{्‍ह} clusters that represent single voiceless sonorants.  In the second mismatch, the
orthography hides a contrast.  Bantawa writes /\ipa{ɨ}/ mostly as the inherent vowel, and Dhimal's
New Testament orthography does not mark the glottal stop or length contrasts described by King.  The
latter case is still a frontend problem, but it is not the same metric.

\section{G2P Framework}
\label{sec:g2p}
All frontends are deterministic.  They normalise Unicode, treat Devanagari as akshara-like units,
emit a broad phoneme stream, and apply language-specific rules for inherent vowels, virama,
diacritics, conjuncts, and lexical overrides.  The design choice is conservative.  Every special
case is inspectable and can be traced to a grammar, lexicon, corpus statistic, or later
native-speaker review.

Limbu illustrates the marked-contrast case.  The frontend maps \dev{ॽ} to /\ipa{ʔ}/,
\dev{ः} to length /\ipa{ː}/, and nukta-marked vowel signs to /\ipa{ɛ}/ and /\ipa{ɔ}/.  It does not
apply Nepali schwa deletion; its source corpus overwhelmingly gives unambiguous word endings, and
remaining bare endings are mostly loans or names.  A Nepali frontend cannot represent the resulting
inventory, so it drops the mark or maps it to the wrong segment.

Bantawa illustrates the hidden-contrast case.  Doornenbal's lexicon shows frequent /\ipa{ɨ}/, but
the Devanagari corpus writes that vowel predominantly with the inherent vowel: in the New Testament
corpus, 4,942 of 5,196 lexicon-snapped /\ipa{ɨ}/ positions are written as \emph{a}.  The Bantawa
frontend therefore combines rules with a conservative lexicon-snap layer.  If a rule-generated
consonant skeleton uniquely identifies a Doornenbal headword modulo the hidden vowel and glottal
alternations, the output snaps to the lexicon form; otherwise it falls back to the rule output
rather than guessing.  On the TTS corpus, the snap layer applies to 33,297 of 123,916 running word
tokens (26.9\%) and changes the emitted phone string for 5,387 tokens (4.3\%), mainly recovering
hidden /\ipa{ɨ}/ and /\ipa{ʔ}/.  This cannot be treated as a 100\% spelling rule, and the paper
reports it as lexical recovery.

Dhimal is similar in spirit but has a stronger lexicon.  After documented convention
normalisation, the frontend reaches 96.4\% exact match against 7,058 SIL Webonary pronunciations
and 0.59\% character PER, while a corpus gate over 7,830 New Testament lines emits 986,448 phonemes
with no unmapped graphemes and no non-IPA leakage.  King 2009 independently confirms the relevant
contrasts: a glossary cross-check gives 847 byte-identical King--SIL agreements, including source
evidence for 320 glottal-marked and 167 length-marked words.  The NT spelling omits glottal stop
and length, so those contrasts require audio or native review, not more text rules.

\section{Contrast Evaluation}
\label{sec:eval}
The evaluation framework is designed around what the orthography makes observable.  It has two
flavors because a single aggregate score would hide two different failure modes.  Flavor A covers
the three languages where Devanagari overtly marks a non-Nepali contrast: Limbu, Magar, and Gurung.
This test needs no trusted full pronunciation dictionary.  We sample attested word types containing
the mark, compare a system's output for the word against its output after the mark is removed, and
classify the result as \emph{correct} (the committed contrastive feature appears),
\emph{collapsed} (outputs are identical or the contrast is lost), or \emph{corrupted} (the strings
differ, but by the wrong feature).  The comparison systems are realistic baselines for a user trying
Devanagari text: the production Nepali frontend and espeak-ng Nepali.  This setup avoids falsely
crediting a system that makes strings different by spelling out a mark or inserting /\ipa{h}/.

For both flavors, the unit of analysis is a word type rather than a token, so highly repeated Bible
or curriculum words do not dominate the estimate.  We report exact counts, percentages, and Wilson
95\% confidence intervals for binomial-style recovery or preservation rates.  The 100\% rows are
therefore finite-sample results with lower confidence bounds, not claims of universal correctness.

\begin{figure}[t]
\centering
\includegraphics[width=\columnwidth]{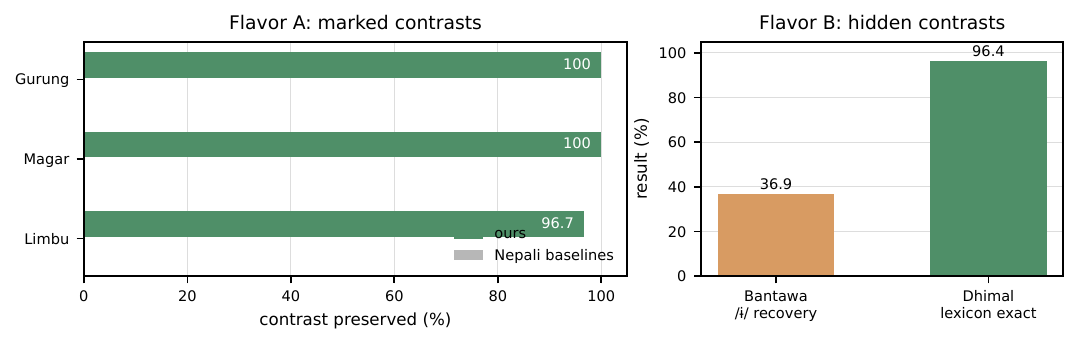}
\caption{Current G2P results, split by the two evaluation flavors.  Marked-contrast preservation is
not pooled with hidden-contrast lexical recovery.}
\label{fig:g2p}
\end{figure}

\begin{table}[t]
\centering
\caption{Flavor A: orthography marks the contrast; the test asks whether the contrast survives the
frontend.}
\label{tab:preserve}
\resizebox{\columnwidth}{!}{%
\small
\begin{tabular}{@{}L{0.5in}L{1.0in}L{0.52in}L{0.82in}L{0.42in}L{0.42in}@{}}
\toprule
Language & contrast set & ours & 95\% CI & Nepali & espeak \\
\midrule
Limbu & glottal, length, lower-mid vowels & \textbf{580/600} & [94.9,97.8] & 0/600 & 0/600 \\
Magar & final \dev{क}$\to$\ipa{ʔ}; \dev{C्ह} breathy series & \textbf{284/284} & [98.7,100] & 0/284 & 0/284 \\
Gurung & \dev{ल्‍ह म्‍ह न्‍ह ङ्‍ह} sonorants & \textbf{761/761} & [99.5,100] & 0/761 & 0/761 \\
\bottomrule
\end{tabular}
}
\end{table}

Table~\ref{tab:preserve} is the headline preservation result.  Limbu's 600-word evaluation samples
200 attested words for each mark; the sub-scores are 100\% for glottal stop, 90.5\% for length, and
99.5\% for lower-mid vowels.  The length misses are a documented decomposed-vowel edge case, not a
loss of the length segment.  Magar's result covers 141 final-\dev{क} cases and 143 \dev{C्ह}
conjunct cases, and also has an independent coarse PER comparison against the SIL dictionary:
11.0\% for the Magar frontend versus 94.4\% for the production Nepali G2P and 65.5\% for espeak-ng.
Gurung's 761 cases cover four voiceless-sonorant clusters.  All three preservation results are
stable across ten random seeds, and the Nepali baselines are 0\% on every seed because their phone
inventories lack the target contrasts.

\begin{table}[t]
\centering
\caption{Flavor B: orthography hides the contrast; the frontend must recover it lexically.  These
are different metrics and are not pooled with Table~\ref{tab:preserve}.}
\label{tab:recover}
\resizebox{\columnwidth}{!}{%
\small
\begin{tabular}{@{}L{0.58in}L{1.05in}L{0.78in}L{0.9in}@{}}
\toprule
Language & metric & result & statistic \\
\midrule
Bantawa & /\ipa{ɨ}/ recovery & \textbf{83/225} & 36.9\%, CI [30.9,43.4] \\
Dhimal & lexicon exact match & \textbf{6804/7058} & 96.4\%, CI [95.9,96.8]; char-PER 0.59\% \\
\bottomrule
\end{tabular}
}
\end{table}

Flavor B covers languages whose corpus orthography hides the contrast.  Here the mark-drop test
would be meaningless because there is no mark to drop; the evaluation must be lexical.  Bantawa has
no clean Devanagari mark for glottal stop or vowel length in the available corpus, and /\ipa{ɨ}/ is
written as ordinary \emph{a}.  The 36.9\% number therefore measures lexical recovery on 225 attested
/\ipa{ɨ}/ words, not orthographic preservation.  The 142 misses are ambiguous skeletons where the
snap layer refuses to guess, so they fall back to the Nepali-like reading rather than producing an
incorrect special phone.  Dhimal's number is likewise lexicon-grounded segmental accuracy, not a
contrast percentage: the NT spelling does not mark the glottal and length contrasts that the grammar
records.

\section{From Text to Speech}
\label{sec:tts}
The frontends feed Piper/VITS-style single-speaker TTS pipelines, with natural reference audio drawn
from Bible recordings where available \cite{kim2021vits,piper2023}.  The speech evaluation is
designed in two layers.  First, each checkpoint receives diagnostics that do not require a competing
system: held-out MCD-DTW, Allosaurus phone-PER, DNSMOS, and speaker similarity where available.
Second, when a contrast has an automatic acoustic proxy, we test it directly: duration ratio and a
paired sign test for vowel length, H1--H2 and a one-sided Mann--Whitney test for breathy voice, and
onset voicing fractions for Gurung's voiceless sonorants.  Automatic signal quality by itself is
not the contribution.  The contribution is whether a language-aware frontend can put a contrast into
the input representation and, where the acoustic model cooperates, into the waveform.

The comparison regime depends on the released baseline.  MMS gives a direct Limbu comparison now and
a Dhimal comparison once our checkpoint is audited.  For Magar, Bantawa, and Gurung there is no
released MMS TTS/ASR comparator, so those rows are framed as first-system diagnostics rather than
head-to-head wins.

\begin{table}[t]
\centering
\caption{Current TTS evidence and limits for the first revision.}
\label{tab:ttsledger}
\resizebox{\columnwidth}{!}{%
\small
\begin{tabular}{@{}L{0.5in}L{1.05in}L{1.45in}L{1.15in}@{}}
\toprule
Lang. & status & strongest speech number & caveat \\
\midrule
Limbu & ours vs MMS & length median 1.59$\times$ vs 1.09$\times$; DNSMOS loses 2.90 vs 3.22 & only length is a win \\
Bantawa & epoch 59 & MCD-DTW 6.96 dB; ECAPA 0.696; PER 0.591 & no competitor TTS \\
Magar & epoch 49; breathy probe epoch 29 & MCD 9.846; PER 0.589; DNSMOS 2.937; SECS 0.812 & breathy contrast null \\
Gurung & epoch 19 & MCD 13.98$\to$8.85$\to$8.87; /\ipa{ɬ}/ probe $p=0.042$ & nasals null \\
Dhimal & manifests ready & 7,844 kept verses; 25,887 clips; 50 phones & no audited checkpoint \\
\bottomrule
\end{tabular}
}
\end{table}

Limbu is the deepest completed comparison because Meta MMS provides a Limbu TTS voice.  Both
systems are VITS-like, but MMS is a mature character-level model while ours is an early
explicit-G2P checkpoint, so overall quality is confounded.  The contrast-specific result is narrow
but strong: on 36 attested monosyllabic length minimal pairs, our system gives a median long/short
voiced duration ratio of 1.59$\times$ (mean 2.99$\times$), with the long member longer in 75\% of
pairs (sign-test $p=0.004$).  MMS is at chance: median 1.09$\times$, 58\%, $p=0.41$.  This is the
one automatic TTS win we claim.

The losses matter.  MMS is cleaner by DNSMOS (OVRL 3.22 versus 2.90) and has lower Allosaurus
phone-PER on 16 held-out sentences (0.444 versus 0.551) \cite{reddy2021dnsmos,li2020allosaurus},
even though that PER reference is biased toward our own frontend.  Automatic glottal-stop probes are
null for both systems: creak is uncorrelated with \dev{ॽ} count, and a weak closure correlation
disappears after controlling for voiceless obstruents.  Gemination is not demonstrable.  So the
speech claim is not that the new voice is better than MMS.  It is that explicit G2P gives one robust
phonemic contrast that the character model does not reliably realise.

\begin{figure}[t]
\centering
\includegraphics[width=\columnwidth]{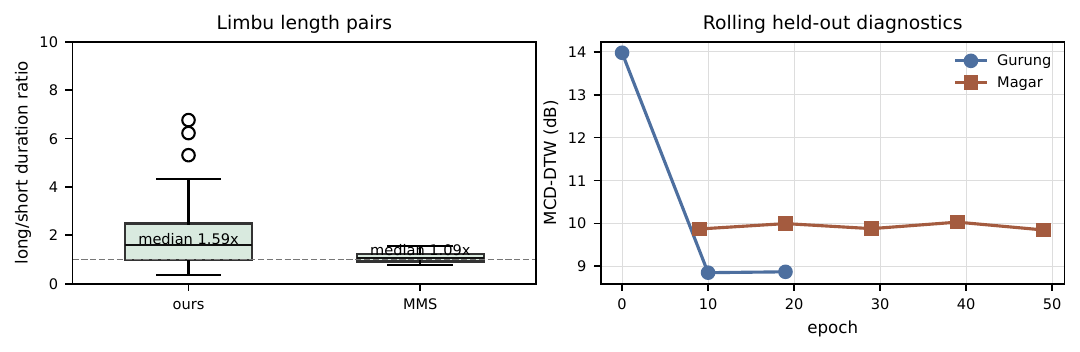}
\caption{Speech diagnostics available for the first revision.  Left: Limbu long/short vowel ratios
show the narrow contrast-specific win over MMS.  Right: rolling MCD-DTW curves for Magar and
Gurung are checkpoint diagnostics, not final quality claims.}
\label{fig:tts}
\end{figure}

For the other languages, the rolling automatic results are reported as they exist.  Bantawa has a
complete single-system TTS report: 7,726 filtered utterances from 7,938 aligned verse segments,
22.6 hours after forced alignment, best checkpoint epoch 59 by MCD-DTW at 6.96 dB on six held-out
verses, ECAPA speaker cosine 0.696, and Allosaurus phone-PER 0.591.  Because no MMS Bantawa TTS
model exists, these are checkpoint and pipeline diagnostics, not superiority claims.  Magar has
held-out automatic diagnostics at epoch 49 of a planned longer run: MCD 9.846 dB, PER 0.589, DNSMOS
OVRL 2.937 versus 3.202 for natural reference, and speaker cosine 0.812.  Its epoch-29 breathy-voice
realisation probe is a null: median H1--H2 differs by only +0.06 dB, with a one-sided Mann--Whitney
$p=0.1295$ and sign test 8/17 cells.
Gurung is also mid-training: its held-out MCD improved from 13.98 dB at warm start to 8.85 dB at
epoch 10 and 8.87 dB at epoch 19.  The latest epoch-19 onset probe finds /\ipa{ɬ}/ partly realised
(cluster voiced fraction 0.70 versus 0.85 for plain /\ipa{l}/, $p=0.042$), while the voiceless
nasals remain null; the result is window-sensitive and therefore scoped as a diagnostic.  Dhimal has
alignment and Piper manifests ready---7,844 kept verse utterances at 99.35\% alignment yield, plus
25,887 phrase-level clips and a 50-phone inventory---but no audited TTS checkpoint in the repository
yet.

\section{Data, Release, and Limitations}
\label{sec:limits}
The binding constraints are data provenance and speaker verification.  The usable corpora are
largely Bible, curriculum, dictionary, and newspaper material with restrictive or unclear
redistribution rights, so the underlying text and audio are not released.  We release frontends,
evaluation harnesses, and derived tooling; model release depends on the source license of each
language's audio.  Native speakers remain the final authority on pronunciation.  The current paper
reports measured results only: unrun speech contrast probes are not filled by analogy from another
language.

\begin{figure}[t]
\centering
\includegraphics[width=\columnwidth]{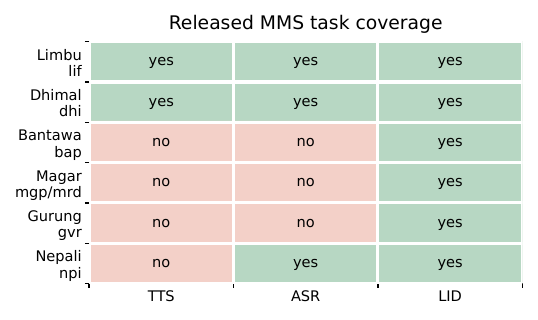}
\caption{MMS coverage relevant to the novelty claim.  Magar, Bantawa, and Gurung have MMS LID
coverage but no released MMS TTS or ASR checkpoint; Limbu and Dhimal do have MMS TTS/ASR.}
\label{fig:mms}
\end{figure}

\section{Related Work}
This work sits between low-resource G2P, speech frontend engineering, and first-system speech work.
Epitran and WikiPron provide broad multilingual pronunciation resources, but do not cover these
Devanagari adaptations at the required scale \cite{mortensen2018epitran,lee2020wikipron}.  Brahmic
schwa-deletion work for Hindi and Punjabi is the closest high-resource analogue, but our problem is
the inverse: several target languages intentionally add or hide contrasts that Nepali does not have
\cite{arora2020schwa}.  MMS demonstrates that massively multilingual TTS can cover many languages,
including Limbu and Dhimal, but its released voices are character-level models rather than explicit,
inspectable frontends \cite{pratap2024mms}.  For Magar, Bantawa, and Gurung, MMS provides language
identification coverage but not released TTS or ASR models; this is why our novelty claim is first
TTS/G2P for those languages, not first speech technology of any kind.  We follow endangered-language
and participatory NLP work in treating systems as community infrastructure whose claims must be
scoped to the data and the evaluation that actually exist.  We do not count broad zero-shot TTS
catalog claims as language-specific prior art unless the ISO code and evaluated language match
\cite{zhang2020chren,taguchi2024killkan,nekoto2020participatory}.

\section{Conclusion}
Shared script is not shared phonology.  Across six languages of Nepal, a Nepali Devanagari frontend
collapses the contrasts that the smaller languages need to preserve or recover.  Explicit,
inspectable G2P frontends make those decisions visible, testable, and reusable.  The text-level
contrast results are already strong; the speech results are intentionally more modest, with one
robust Limbu length win, several honest nulls, and first-system diagnostics for languages with no
released TTS comparator.

\end{document}